\documentclass{article}
\usepackage{iclr2027_conference,times}

\usepackage{amsmath,amsfonts,bm}

\usepackage{hyperref}
\usepackage{url}

\usepackage{graphics}
\usepackage{epsfig}
\usepackage{mathptmx}
\usepackage{amssymb}

\usepackage{xcolor}

\usepackage{algorithm}
\usepackage{algpseudocode}
\usepackage{wrapfig}
\usepackage{caption}
\usepackage{subcaption}

\title{What Your Policy Cannot See: Robot Data\\Curation via Observability Estimation}

\author{\textbf{Tian Gao\thanks{Equal contribution. Correspondence to: Tian Gao \textless{}\href{mailto:tiangao@stanford.edu}{tiangao@stanford.edu}\textgreater{}.}\quad Zhengxu Yan\footnotemark[1]\quad Anubha Mahajan\quad Rohan Tan Bhowmik}\\[0.2em]\textbf{Joey Hejna\quad Dorsa Sadigh\quad Chelsea Finn}\\[0.5em]Stanford University}

\newcommand{\MethodName}{FOCUS}

\iclrfinalcopy
\begin{document}

\maketitle

\begin{abstract}
Robot imitation learning performance depends critically on the quality of demonstration data. Even successful demonstrations may omit action-relevant information, an aspect of data quality that remains underexplored in robot data curation. We introduce \MethodName{}, an information-theoretic framework for quantifying observability in offline robot demonstrations, defined as the extent to which policy observations contain the action-relevant information needed to determine an appropriate action. Our key idea is to test whether an auxiliary observation provides information about the demonstration action beyond what is contained in the policy observation. We instantiate this idea using conditional mutual information between the auxiliary observation and actions given policy observations. We use the resulting observability scores to rank demonstrations, filter those with low observability, and train imitation learning policies on the retained data.
Empirically, our scores generally rank demonstrations in agreement with human observability judgments across two simulated and four real-robot manipulation tasks. Across six manipulation tasks, \MethodName{} improves closed-loop policy success by an average of 20.5 percentage points over training on the full dataset while retaining only 60\% of the demonstrations. The project website is available at \url{https://focus-observability.github.io/}.
\end{abstract}

\section{Introduction}

\begin{figure*}[t]
    \centering
    \includegraphics[width=\textwidth]{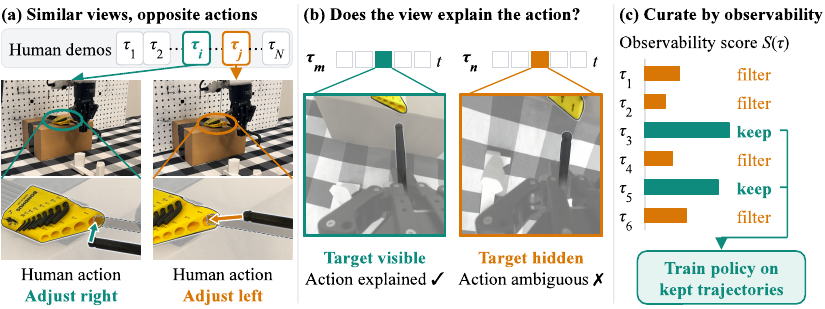}
   \caption{\textbf{Observability in Dataset.} (a) When the insertion region is occluded in the policy's views, two human demonstrations can pair similar observations with opposite corrections. (b) In a different pair of demonstrations, seeing the target helps explain the correction, while occlusion leaves it ambiguous. (c) \MethodName{} ranks demonstrations by observability and trains the policy on the highest-scoring ones.}
\label{fig:teaser}
    \vspace{-0pt}
\end{figure*}

Modern robot policies are trained on increasingly large, heterogeneous datasets collected across robot platforms, environments, and teleoperators~\citep{khazatsky2024droid}, which makes data quality difficult to control. Increasing dataset size alone does not guarantee improved downstream policy performance~\citep{du2023behavior,hejna2025robot,zhang2025scizor}, motivating data curation methods that select useful robot data. One fundamental requirement of useful data is that the observations selected as policy inputs contain the information needed to predict an appropriate action. For example, during tool insertion, a tool offset to the left or right of a target hole requires correction in opposite directions. If the insertion region is occluded or outside the camera views, these situations may appear indistinguishable to the policy (Fig.~\ref{fig:teaser}). Moreover, the teleoperator may act using information not included in these policy inputs, leaving indistinguishable observations paired with conflicting action targets~\citep{weihs2021bridging}. This ambiguity is especially problematic in high-precision tasks, where small differences in alignment or contact state determine the required correction. We refer to the extent to which the policy inputs contain the information needed to determine an appropriate action as \emph{observability}.

Existing robot data curation methods characterize useful demonstrations through properties such as execution quality~\citep{kuhar2023learning,zhang2025scizor}, diversity and coverage~\citep{hejna2025robot,sirigiri2026diversity}, relevance to the target task~\citep{du2023behavior}, and downstream influence on policy return or validation loss~\citep{agia2025cupid,lee2026quality}. These criteria capture important dimensions of data quality, but do not explicitly separate missing action-relevant information from other sources of action uncertainty. Consequently, even after curation according to these criteria, a dataset may retain demonstrations with poor observability that provide ambiguous supervision. Detecting such observability failures from demonstrations is difficult. Conditional action entropy is one proxy: DemInf relates it to the influence of privileged information as part of its mutual-information criterion~\citep{hejna2025robot}. High action uncertainty can also arise from variation in demonstrator behavior or action noise~\citep{gandhi2023eliciting,belkhale2023data,hejna2025robot}, so action uncertainty alone cannot determine whether a demonstration is poorly observable.

We introduce \MethodName{}, a \textbf{F}ramework for \textbf{O}bservability-based \textbf{Cu}ration and \textbf{S}coring of offline robot demonstrations grounded in information theory. Our key idea is to estimate observability by measuring how much an auxiliary observation $O_{\mathrm{aux}}$ reveals about the demonstrated action $A$ beyond the policy observation $O$. We quantify this additional information using conditional mutual information (CMI), $I(A;O_{\mathrm{aux}}\mid O)$. A large CMI indicates that $O$ lacks action-relevant information available in $O_{\mathrm{aux}}$. A small CMI means the auxiliary observation adds little, which can also occur when both observations miss the same cue.

We study two variants of \MethodName{} that probe what the current policy observation misses. \MethodName{}-extra uses an extra camera view at the current timestep to reveal cues hidden from the policy. \MethodName{}-history uses an earlier image from the policy's own camera stream to recover cues that may no longer be visible. It requires no extra camera. For example, a gripper may occlude a target that is visible from the side or was visible just before the grasp. Both variants average transition scores over each demonstration and discard the lowest-scoring demonstrations before policy training.

Across two simulated and four real-robot manipulation tasks, our scores generally align with human observability judgments, with agreement depending on the auxiliary information available. Fine-tuning the $\pi_{0.5}$ vision-language-action (VLA) policy~\citep{intelligence2025pi} on the top 60\% of demonstrations selected by \MethodName{}-extra and \MethodName{}-history improves mean closed-loop success across the six tasks by 17.2 and 23.8 percentage points, respectively, compared with fine-tuning on the full dataset. These results suggest that observability is a useful dimension of demonstration quality for imitation learning.

\section{Related Work}
We review how prior methods quantify different aspects of dataset quality, alongside studies of partial observability in robot learning.

\textbf{Robot Data Curation.}
Demonstration quality substantially affects imitation learning, making data selection important for improving downstream policy performance~\citep{mandlekar2021matters, belkhale2023data}.
Existing curation criteria assess complementary aspects of usefulness, including quality inferred from human preferences~\citep{kuhar2023learning}, behavioral consistency~\citep{gandhi2023eliciting}, task progress~\citep{zhang2025scizor,chen2026sarm,yu2026warp}, smoothness~\citep{kulkarni2026learning}, and diversity or coverage of reusable behaviors~\citep{sirigiri2026diversity,wu2026sieve}.
Retrieval methods assess relevance to a target task by matching behaviors or sub-trajectories and reweighting source data for transfer~\citep{nasiriany2022learning,du2023behavior,lin2024flowretrieval,memmel2025strap,xie2025data,kumar2025collage}. Another line of work estimates data utility for downstream policy learning. Demo-SCORE~\citep{chen2025curating} uses online experience to assess demonstration reliability, while CUPID~\citep{agia2025cupid} estimates data influence on policy return using evaluation rollouts. Both depend on online environment interaction beyond the offline demonstrations. Offline alternatives include DataMIL~\citep{dass2026datamil}, which predicts data utility using a loss on target-task demonstrations, and QoQ~\citep{lee2026quality}, which estimates each training sample's influence on validation loss. These methods assess offline data quality through its estimated effect on the policy loss. Most closely related, DemInf~\citep{hejna2025robot} uses state--action mutual information to favor diverse yet predictable actions. However, uncertainty in actions conditioned on observations can arise from both missing action-relevant information and variation in demonstrator behavior, so action predictability alone does not distinguish these sources. Unlike all of these prior works, we develop a curation criterion that specifically probes information missing from the policy observations.

\textbf{Partial Observability in Robot Learning.}
Partial observability is common in real-world robot learning, where the full environment state is typically unavailable and sensor observations may omit information needed for decision-making. Decision-making under incomplete state information is classically formulated as a partially observable Markov decision process (POMDP)~\citep{aastrom1965optimal,smallwood1973optimal}. For demonstration curation, we ask whether the policy observations contain enough information to choose an appropriate action, even when the full environment state remains unknown. Interactive teacher--student methods adapt guidance or teacher behavior when privileged expert information makes actions difficult to imitate from student observations~\citep{warrington2021robust,weihs2021bridging,messikommer2025student}, but these methods rely on online access to an expert policy during training. Active-perception methods address information limitations by learning behaviors that acquire useful observations~\citep{xiong2025vision,kerr2025eye,hu2026real,wang2026learning}, while our curation setting requires assessing the observations already recorded. Memory-based approaches in reinforcement and imitation learning aggregate past observations and actions to recover information unavailable in the current observations~\citep{heess2015memory,gangwani2020learning,ni2021recurrent,torne2025learning}. Such representations can recover information from past experience, but ambiguities may persist when action-relevant information is absent throughout the recorded history. Moreover, history-conditioned imitation may exploit temporal correlations by inferring and repeating previous actions, yielding low demonstration prediction error but poor policy execution~\citep{wen2020fighting,swamy2022sequence}.
We use auxiliary observations to curate offline demonstrations before policy training. Specifically, we measure how much an additional camera view or an earlier observation reveals about the demonstrated action beyond the current policy input. \MethodName{}-history uses the earlier observation only to score demonstrations during offline curation, leaving the downstream policy architecture and inputs unchanged. This requires no expert queries or further environment interaction.

\section{Preliminaries}
\label{sec:preliminaries}

We consider the problem of learning a robot policy from a fixed set of human demonstrations. We first formalize imitation learning from demonstrations and then introduce the trajectory-level data curation problem.

\subsection{Imitation Learning from Demonstrations}
\label{sec:prelim_il}

Let $\mathcal{D}=\{\tau_i\}_{i=1}^{N}$ denote a fixed demonstration dataset,
where each trajectory
$\tau_i=\{(o_{i,t},a_{i,t})\}_{t=1}^{T_i}$ consists of observations
$o_{i,t}$ and corresponding actions $a_{i,t}$ recorded during demonstration
collection.

Given $\mathcal{D}$, behavioral cloning (BC) trains a policy
$\pi_\theta$ to predict demonstration actions from the corresponding
observations. For policies that predict action chunks, we write the
training objective as
\begin{equation}
    \theta^\star
    =
    \arg\min_{\theta}
    \mathbb{E}_{(o_t,a_{t:t+H-1})\sim\mathcal{D}}
    \left[
        \ell_{\mathrm{BC}}
        \left(
            \pi_\theta(\cdot\mid o_t),
            a_{t:t+H-1}
        \right)
    \right],
    \label{eq:bc_objective}
\end{equation}
where $H$ denotes the prediction horizon and $\ell_{\mathrm{BC}}$ denotes the
loss between the predicted and demonstrated action chunks.
The downstream policy predicts action chunks, while \MethodName{} scores
individual observation--action pairs $(o_t,a_t)$.

\subsection{Demonstration Data Curation}
\label{sec:prelim_curation}

Demonstration data curation selects a subset of $\mathcal{D}$ for downstream
policy training according to a scoring function $S$ that assigns each
trajectory a scalar score. Let $\tau_{(1)},\ldots,\tau_{(N)}$ denote the trajectories
ranked in descending order of $S$, with ties broken arbitrarily. For a
retention ratio $\rho\in(0,1]$, we retain
\begin{equation}
    \mathcal{D}_{\rho}(S)
    =
    \{\tau_{(j)} \mid 1 \leq j \leq K_\rho\},
    \qquad K_\rho = \operatorname{round}(\rho N),
    \label{eq:filter}
\end{equation}
where $\operatorname{round}$ denotes rounding to the nearest integer. Scoring
and filtering are performed using the fixed demonstration dataset and require
no additional environment interaction.

\section{\MethodName{}}
\label{sec:method}

\begin{figure}[t]
    \centering
    \includegraphics[width=\textwidth]{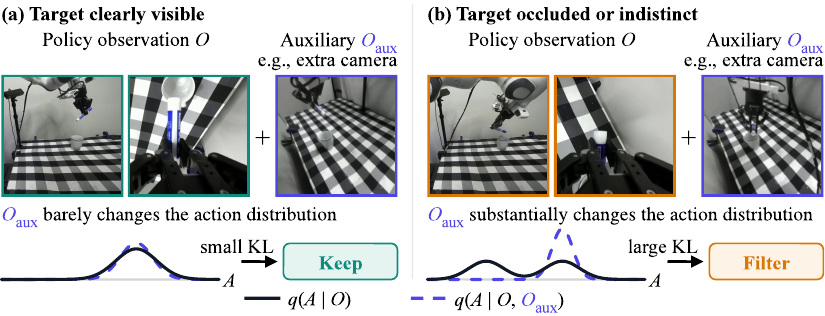}
    \caption{\textbf{Overview of \MethodName{}.} The auxiliary observation $O_{\mathrm{aux}}$ can be an extra camera view (shown) or an earlier observation from the same trajectory. \MethodName{} scores each transition by the negative KL divergence from $q(A\mid O,O_{\mathrm{aux}})$ to $q(A\mid O)$. (a) In this example, the cup opening is visible, so the extra view barely changes the action distribution, yielding a high score. (b) The extra view reveals the obscured opening and substantially changes the distribution, yielding a low score. We average scores over each trajectory and filter out the lowest-scoring trajectories.}
    \label{fig:method}
\end{figure}

In this section, we introduce a framework for quantifying observability in robot demonstrations and using it for data curation (Fig.~\ref{fig:method}). We first define observability and introduce a CMI-based estimator that measures the action-relevant information revealed by auxiliary observations beyond the recorded demonstration observations. We then show how to score and filter demonstrations using either an extra camera view at the current timestep or an earlier observation from the same trajectory.

\subsection{Estimating Observability with Auxiliary Information}
\label{sec:observability_estimation}

Given a demonstration trajectory $\tau=\{(o_t,a_t)\}_{t=1}^{T}$, we define \emph{observability} as the extent to which the recorded observations contain the action-relevant information needed to explain the corresponding demonstration actions. Intuitively, if the observation $O$ contains all information relevant to predicting the demonstration action $A$, then providing an additional observation should not improve our knowledge of $A$. Our goal is to construct a trajectory score $S(\tau)$ that reflects observability and can be used for demonstration curation.

A natural way to quantify observability is through the uncertainty of the demonstration action conditioned on the recorded observation. Let $A$ denote the demonstration action and $O$ the recorded observation being evaluated. The conditional entropy $H(A\mid O)$ characterizes the uncertainty of the action distribution given $O$. However, high conditional action uncertainty can result not only from missing sensory information, but also from multimodality in demonstrator behavior or action noise. Therefore, $H(A\mid O)$ alone cannot distinguish uncertainty caused by missing sensory information.

We introduce an auxiliary observation $O_{\mathrm{aux}}$ to test whether it reveals additional information about $A$. If $O$ already contains all the action-relevant information available in $O_{\mathrm{aux}}$, conditioning on $O_{\mathrm{aux}}$ leaves the action distribution unchanged,
\begin{equation}
    p(A\mid O,O_{\mathrm{aux}})
    =
    p(A\mid O).
    \label{eq:observability_condition}
\end{equation}
When this condition does not hold, the change in the conditional action distribution reflects action-relevant information that is available in $O_{\mathrm{aux}}$ but missing from $O$.

We quantify this change using the expected KL divergence between the two conditional action distributions,
\begin{equation}
    \mathbb{E}_{O,O_{\mathrm{aux}}}
    \left[
        D_{\mathrm{KL}}
        \left(
            p(A\mid O,O_{\mathrm{aux}})
            \,\Vert\,
            p(A\mid O)
        \right)
    \right].
    \label{eq:observability_kl}
\end{equation}
This quantity is precisely the conditional mutual information (CMI)
\begin{equation}
    I(A;O_{\mathrm{aux}}\mid O)
    =
    H(A\mid O)
    -
    H(A\mid O,O_{\mathrm{aux}}).
    \label{eq:observability_cmi}
\end{equation}
The first term measures action uncertainty given the recorded observation, while the second measures the remaining uncertainty after incorporating the auxiliary observation. CMI measures how much additional information $O_{\mathrm{aux}}$ provides about $A$ on average. It cannot detect information missing from both $O$ and $O_{\mathrm{aux}}$.

Since CMI is a distribution-level quantity, we use the conditional KL divergence inside the expectation in Eq.~\ref{eq:observability_kl} to score individual transitions. We negate the divergence so that a smaller change in the action distribution yields a higher observability score,
\begin{equation}
    s_t
    =
    -D_{\mathrm{KL}}
    \left(
        p(A\mid o_t,o_{\mathrm{aux},t})
        \,\Vert\,
        p(A\mid o_t)
    \right).
    \label{eq:transition_observability}
\end{equation}
Averaging over valid observation pairs gives $\mathbb{E}[s_t]=-I(A;O_{\mathrm{aux}}\mid O)$.

\subsection{Auxiliary Information for Observability}
\label{sec:auxiliary_information}

\begin{wrapfigure}[25]{r}{0.55\textwidth}
\begin{minipage}{\linewidth}
\small
\captionsetup{position=top,skip=3pt,justification=raggedright,singlelinecheck=false}
\hrule
\vspace{3pt}
\captionof{algorithm}{\MethodName{}}
\label{alg:focus}
\hrule
\begin{algorithmic}[1]
\Require Variant, lag $k$ ($0$ for \MethodName{}-extra), demonstrations $\mathcal{D}=\{\tau_i\}_{i=1}^{N}$ with $T_i>k$ for all $i$, retention ratio $\rho$, Monte Carlo sample count $M$
\Ensure Selected demonstrations $\mathcal{D}_{\rho}$
\If{using \MethodName{}-extra}
    \State Set $k=0$ and $O_{\mathrm{aux}}=E$ (current view)
\ElsIf{using \MethodName{}-history}
    \State Set $O_{\mathrm{aux}}=O_{\mathrm{hist}}$ (lag $k$)
\EndIf
\State Fit $q_{\mathrm{base}}(A\mid O)$ and $q_{\mathrm{aug}}(A\mid O,O_{\mathrm{aux}})$ by minimizing action negative log-likelihood over $t=k+1,\ldots,T_i$ in each training trajectory
\For{each trajectory $\tau_i\in\mathcal{D}$}
    \For{each valid transition $t=k+1,\ldots,T_i$}
        \State Sample $\tilde a^{(1)},\ldots,\tilde a^{(M)}$ from $q_{\mathrm{aug}}(\cdot\mid o_{i,t},o_{\mathrm{aux},i,t})$
        \State Estimate the negative KL divergence:
        \Statex $\displaystyle
        s_{i,t}\gets-\frac{1}{M}\sum_{m=1}^{M}
        \log\frac{q_{\mathrm{aug}}(\tilde a^{(m)}\mid o_{i,t},o_{\mathrm{aux},i,t})}
        {q_{\mathrm{base}}(\tilde a^{(m)}\mid o_{i,t})}$
    \EndFor

    \State $S(\tau_i)\gets\frac{1}{T_i-k}\sum_{t=k+1}^{T_i}s_{i,t}$
\EndFor
\State $\mathcal{D}_{\rho}\gets$ the top $K_\rho$ trajectories by score (Eq.~\ref{eq:filter})
\State \Return $\mathcal{D}_{\rho}$
\end{algorithmic}
\medskip
\hrule
\end{minipage}
\end{wrapfigure}

We instantiate \MethodName{} with two sources of auxiliary information. Both variants condition on the same current observation $O$. They differ in the camera and timestep used for scoring.

\paragraph{\MethodName{}-extra.}
We set $O_{\mathrm{aux}}=E$, where $E$ is a synchronized exterior camera view excluded from the policy input. The expected transition score is $-I(A;E\mid O)$.
For example, a side view may reveal a target that the gripper obscures in the policy view. If this additional view helps predict the demonstrated action, the score decreases.

\paragraph{\MethodName{}-history.}
We set $O_{\mathrm{aux}}=O_{\mathrm{hist}}$, where $O_{\mathrm{hist}}$ is an image from one of the policy's cameras recorded $k>0$ timesteps earlier in the same trajectory. The expected transition score is $-I(A;O_{\mathrm{hist}}\mid O)$.
For example, an earlier observation may show the target just before the gripper obscures it. The score decreases when this observation helps predict the current action. History can also reveal motion cues that a single frame cannot capture.

\subsection{Observability-Based Trajectory Filtering}
\label{sec:filtering}

We compute an observability score $s_t$ for each transition with an available auxiliary observation. We filter at the trajectory level rather than removing individual transitions for two reasons. First, transition-level estimates can be noisy, making individual-transition filtering unstable. Second, a low-observability transition may result from preceding behavior that leads the system into a poorly observed state, so removing only that transition retains the behavior that produced it. We therefore use the trajectory as the unit of data curation.

We compute the observability score $S(\tau_i)$ for each demonstration by averaging the scores of all valid transitions in the episode. Given a retention ratio $\rho$, we apply Eq.~\ref{eq:filter} to retain the highest-scoring trajectories for downstream behavioral cloning.

Algorithm~\ref{alg:focus} summarizes density fitting, transition scoring, and trajectory selection for either auxiliary-information source.

\subsection{Implementation Details}
\label{sec:implementation}

For each variant, we train two density models. Each uses ResNet-18 image encoders and a two-layer MLP to predict the parameters of a Gaussian mixture model (GMM) over actions. The baseline model $q_{\mathrm{base}}$ uses the current wrist and exterior images and the robot's proprioceptive state. The augmented model $q_{\mathrm{aug}}$ also receives one RGB image. \MethodName{}-extra uses the extra exterior camera at $t$, while \MethodName{}-history uses one of the policy's cameras at $t-40$. For \MethodName{}-history, we exclude the first 40 timesteps of each trajectory from both density model training and scoring.

We estimate $-D_{\mathrm{KL}}(q_{\mathrm{aug}}\Vert q_{\mathrm{base}})$ using $1{,}024$ Monte Carlo samples from $q_{\mathrm{aug}}$ per valid timestep and average the scores over each trajectory. We use a single density-model seed for downstream selection and average the offline ranking metric over three seeds. Appendix~\ref{app:experimental_details} provides additional implementation details.

\section{Experiments}
We investigate four questions.
\textbf{Q1:} Does the observability score identify partially observable demonstrations?
\textbf{Q2:} Does observability-based data curation improve downstream imitation learning?
\textbf{Q3:} What does the observability score capture?
\textbf{Q4:} How does \MethodName{} perform with different choices of auxiliary observations?

\subsection{Experimental Setup}
\label{sec:experimental_setup}
We evaluate two variants of \MethodName{} that differ in the auxiliary observation used for scoring. \MethodName{}-extra uses the current image from an extra exterior camera, and \MethodName{}-history uses an image recorded 40 timesteps earlier by one of the policy's cameras. Both variants use the same policy inputs at deployment.

\begin{figure*}[t]
    \centering
    \includegraphics[width=\textwidth]{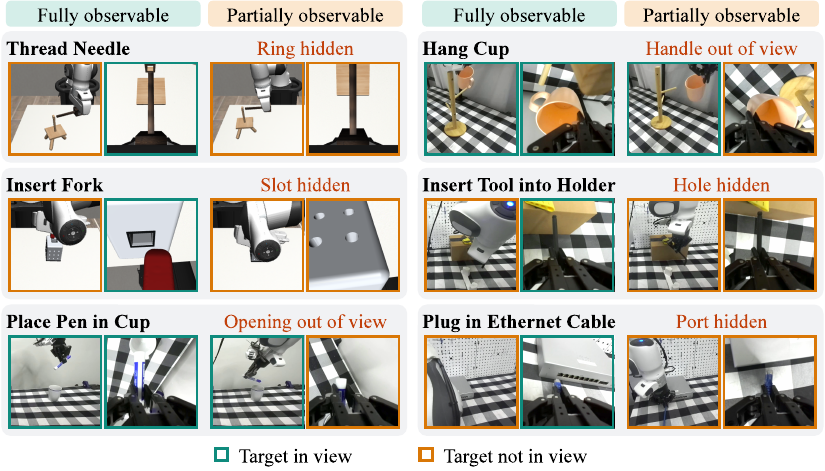}
    \caption{\textbf{Tasks and observability annotations.} For each task, we show the policy's exterior (left) and wrist (right) views at the same interaction phase in two demonstrations. Colored outlines indicate target visibility in each view. Orange text identifies the cue missing from the wrist view. We label each demonstration as fully or partially observable based on whether the two views together reveal enough information to infer the demonstrated action. Appendix Fig.~\ref{fig:tasks_aux_views} also shows the auxiliary camera view.}
    \label{fig:tasks_observability}
\end{figure*}

\begin{figure*}[t]
    \centering
    \includegraphics[width=\textwidth]{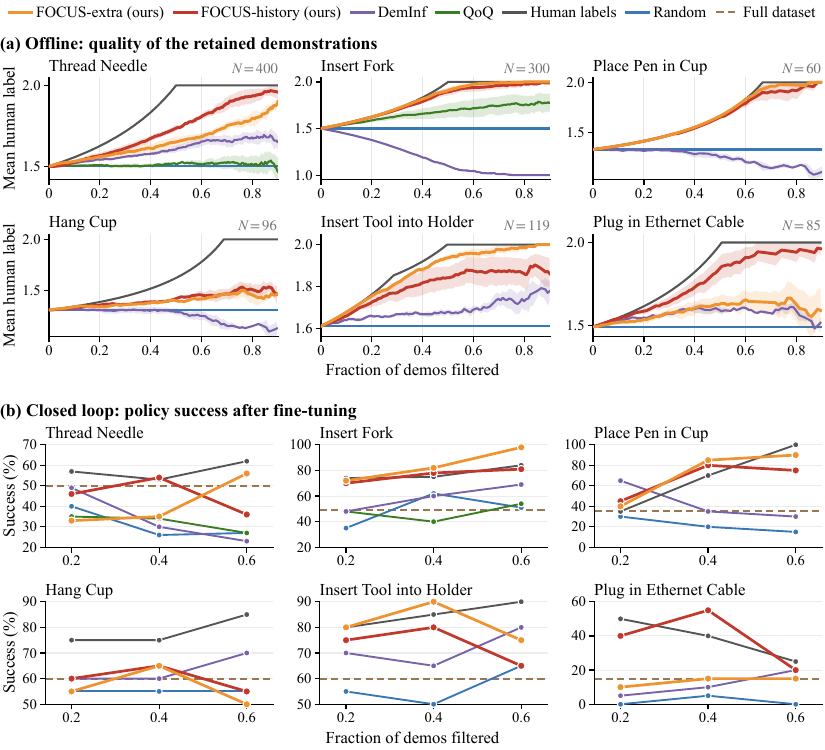}
    \captionsetup{font=small,skip=4pt}
    \caption{\textbf{Observability and policy success across six tasks.}
    Both panels show the fraction of demonstrations removed, so $0.4$ corresponds to $60\%$ retention.
    (a) Mean human label of retained demonstrations ($1$ for partially observable, $2$ for fully observable). Shading shows the standard error over three density-model seeds.
    (b)~Closed-loop success rate after fine-tuning the $\pi_{0.5}$ VLA policy.}
    \label{fig:main_results}
\end{figure*}

\paragraph{Tasks and Datasets.}
We evaluate our method on two simulated and four real-robot manipulation tasks (Fig.~\ref{fig:tasks_observability}). The simulated tasks are ``Thread Needle'' and ``Insert Fork'', implemented in robosuite~\citep{zhu2020robosuite}. Thread Needle is adapted from the MimicGen Threading environment~\citep{mandlekar2023mimicgen}, while Insert Fork is based on the fork insertion task from Play2Perfect~\citep{lum2026play2perfect}. The real-robot tasks---``Place Pen in Cup'', ``Hang Cup'', ``Insert Tool into Holder'', and ``Plug in Ethernet Cable''---are performed on the DROID setup~\citep{khazatsky2024droid} with a Franka Panda.

\paragraph{Observability Annotations.} For each task, we collect successful demonstrations that vary in how well the task-relevant state is captured by the policy's observations. We manually annotate each trajectory as fully or partially observable based on whether the camera views clearly capture the information needed to infer the demonstrated action during task-critical phases. For example, partial observability may arise when the camera views do not clearly reveal a tool's alignment with a holder opening or the position of a cup handle relative to a peg. Figure~\ref{fig:tasks_observability} summarizes the observability criterion for each task and shows representative fully and partially observable demonstrations.
We use these labels to evaluate the rankings and to select demonstrations for a human-curated reference. Neither \MethodName{} variant uses labels for scoring or policy training.

\paragraph{Policy Training.}
We fine-tune OpenPI $\pi_{0.5}$ policies~\citep{intelligence2025pi} with LoRA adapters in the PaliGemma backbone and action expert. Within each task, we keep initialization and the number of policy updates fixed across subsets.
Each policy takes an exterior-camera image, a wrist-camera image, robot state, and a task-language instruction, and predicts 16-step action chunks with seven arm-joint commands and one gripper command. Both variants use their auxiliary observations only for scoring. Detailed training settings are provided in Appendix~\ref{app:experimental_details}.

\paragraph{Baselines and Evaluation.}
For each task, we retain the top $40\%$, $60\%$, or $80\%$ of demonstrations in each ranking. We compare against training on all demonstrations, size-matched random selection, and DemInf~\citep{hejna2025robot}, which ranks demonstrations by estimated mutual information. On the two simulated tasks, we also evaluate QoQ~\citep{lee2026quality}, which estimates each demonstration's influence on validation loss. Appendix~\ref{app:curation_baselines} describes these baselines.

Our primary metric is closed-loop task success (see Appendix~\ref{app:experimental_details} for task-specific criteria). We train one policy per condition and evaluate it over 100 rollouts per simulated task and 20 per real-robot task. We average success rates equally across tasks. For offline evaluation, we compute the mean human observability label of the retained demonstrations and average this metric over three seeds.

\subsection{Does the Observability Score Identify Partially Observable Demonstrations?}
\label{sec:score_alignment}
Both \MethodName{} variants tend to filter out partially observable demonstrations first (Q1, Fig.~\ref{fig:main_results}(a)). At $60\%$ retention, both retain a larger fraction of fully observable demonstrations than random selection and DemInf on all six tasks. The difference is especially clear on Insert Fork. \MethodName{} retains nearly all demonstrations with a visible slot, whereas DemInf preferentially discards them. Strong state--action dependence may coexist with ambiguity about the final alignment.

Agreement with human labels weakens when the auxiliary observation also misses the critical cue. On Hang Cup, the handle and cup are the same color, so both variants may struggle to locate the handle relative to the peg. On Plug in Ethernet Cable, \MethodName{}-extra faces a similar problem because the extra camera offers little detail about the small port. In either case, the predicted action distribution may change little even when the policy lacks information needed for alignment.

\subsection{Does Observability-Based Data Curation Improve Downstream Imitation Learning?}
\label{sec:downstream_results}
Both variants improve mean closed-loop success over full-data training at all three retention ratios (Q2, Fig.~\ref{fig:main_results}(b)). The largest gain, averaged across tasks and variants, is $20.5$ percentage points at $60\%$ retention. At this ratio, both variants outperform DemInf on every task and QoQ on both simulated tasks. With the same subset size and training budget, random selection lowers mean success relative to full-data training. This suggests that the gains depend on which demonstrations we retain.

Observability may help the policy learn to recover from errors. When the Ethernet port is partly hidden, similar observations can call for opposite corrections. We observed more successful recovery attempts when the policy kept the port in view. On Thread Needle, even human curation yields only a small gain at this retention ratio. A likely reason is that slight errors in needle position or orientation can prevent insertion even with a clear view of the opening.

Roughly half the demonstrations are fully observable, so moderate filtering may remove many ambiguous examples while preserving behavioral diversity.

\subsection{What Does the Observability Score Capture?}
\label{sec:score_interpretation}

\makeatletter
\newcommand{\stopwrap}{\par\ifnum\c@WF@wrappedlines>\@ne\@tempcnta\c@WF@wrappedlines\advance\@tempcnta\m@ne\vskip\@tempcnta\baselineskip\fi\WFclear}
\makeatother
\begin{wrapfigure}{r}{0.6\textwidth}
    \vspace{-8pt}
    \centering
    \captionsetup{font=small,skip=3pt,justification=centering}
    \includegraphics{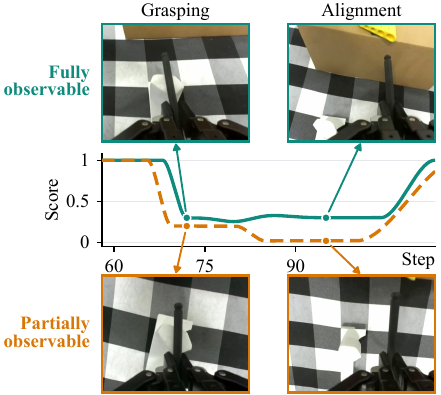}
    \caption{\textbf{Timestep-level observability.} Negative KL scores are normalized to $[0,1]$ for display.}
    \label{fig:qualitative}
    \vspace{-6pt}
\end{wrapfigure}
Figure~\ref{fig:qualitative} shows how the observability score varies across two demonstrations of Insert Tool into Holder (Q3). In both cases, the score drops when the gripper blocks the view of the tool during grasping. The scores diverge as the robot aligns the tool with the holder. The score falls further only in the demonstration where the wrist camera loses sight of the opening.

A low score at a single timestep can therefore be misleading. The drop during grasping tells us little about whether the robot can see the opening when it needs to align the tool. The difference in scores during alignment reflects the cue human annotators use to distinguish the two demonstrations.
\stopwrap

\subsection{How Does \MethodName{} Perform with Different Choices of Auxiliary Observations?}
\label{sec:auxiliary_comparison}
Both earlier images and extra camera views help \MethodName{} select useful demonstrations (Q4, Fig.~\ref{fig:main_results}). Which source helps more depends on the information missing from the policy's inputs. An extra camera view can clarify the current alignment of two objects, while an earlier image can reveal a previously visible target or help distinguish different motions through the same pose.

On Place Pen in Cup, both variants closely follow the human ranking. When the cup opening falls outside the wrist view, the extra camera can reveal whether the pen tip is over the opening or needs a lateral adjustment. If the cup remains stationary, the scorer can also compare the opening's location in an earlier image with the pen's current position.

At $60\%$ retention, \MethodName{}-history owes its higher mean success to Plug in Ethernet Cable. The connector can appear close to the port both during an initial approach and during a corrective motion. Even when the extra camera cannot resolve the port clearly, comparing an earlier image with the current observations may help the scorer distinguish these actions.

\section{Conclusions}
We presented \MethodName{}, an information-theoretic framework for curating robot demonstrations based on observability. \MethodName{} measures how much an extra camera view or an earlier observation changes the predicted distribution of actions given the policy's inputs. A large change suggests that the policy lacks information needed to explain the demonstrator's action. We use this signal to select demonstrations for imitation learning without requiring human annotations or additional sensors at deployment. Across six manipulation tasks, fine-tuning $\pi_{0.5}$ on the top $60\%$ of demonstrations improved closed-loop success by $20.5$ percentage points over full-data training, averaged across both variants.

The main limitation of \MethodName{} is that it can detect missing information only if an auxiliary observation reveals it. When both sources omit a critical cue, the two models can agree on the action distribution even when the correct action is ambiguous. Future work could extend our CMI-based score to multimodal demonstrations by testing what tactile signals and audio reveal beyond the policy's inputs. For example, tactile feedback could indicate that an object is slipping, while an audible click could signal that the robot should stop pushing.

Our findings suggest that observability is one of the key aspects of demonstration quality for imitation learning. The same demonstration may provide clear guidance to one policy and ambiguous supervision to another, depending on what each can observe. We envision using observability estimates both to select data for a given policy and to identify which additional sensor inputs would help a robot learn from demonstrations it currently struggles to imitate.

\ificlrfinal
\subsubsection*{Acknowledgments}
We thank Suvir Mirchandani, Jubayer Ibn Hamid, John Yao, Anikait Singh, and other members of the Stanford IRIS Lab and the Stanford ILIAD Lab for helpful discussions. This research was supported in part by PECASE, NSF CAREER Award No.~1941722, and NSF CAREER Award No.~2237693.

\fi

\appendix

\section{Appendix}

\subsection{Experimental Details}
\label{app:experimental_details}
We provide the dataset, scoring, and policy-training details underlying the experimental setup.

\paragraph{Dataset populations.}
Figure~\ref{fig:main_results}(a) reports rankings for 400 Thread Needle, 300 Insert Fork, 60 Place Pen in Cup, 96 Hang Cup, 119 Insert Tool into Holder, and 85 Plug in Ethernet Cable demonstrations.

\paragraph{Density models.}
Both variants in Sec.~\ref{sec:auxiliary_information} use the same baseline observation $O$ for density estimation. It includes the wrist and base exterior RGB images, joint positions, measured joint velocities, and gripper position. \MethodName{}-extra augments $O$ with a synchronized exterior view $E$. \MethodName{}-history augments $O$ with a single RGB image recorded 40 timesteps earlier by one of the policy's cameras, as described in Sec.~\ref{sec:implementation}. The auxiliary inputs are used only for scoring.
Each model uses ResNet-18 image encoders and a two-layer MLP. It predicts a five-component Gaussian mixture over actions.

\paragraph{Training and scoring.}
For each variant, we independently train the baseline and augmented models by minimizing negative log-likelihood with Adam, a constant learning rate of $10^{-4}$, and a batch size of 128. We estimate the negative KL divergence with $1{,}024$ samples per valid timestep and average over $T_i$ timesteps for \MethodName{}-extra or $T_i-40$ for \MethodName{}-history.

\paragraph{Policy training and data selection.}
We fine-tune a separate pretrained OpenPI $\pi_{0.5}$ policy for each task and selected subset using LoRA adapters in the PaliGemma backbone and action expert, with ranks 16 and 32, respectively. Policies receive an exterior-camera image, a wrist-camera image, robot state, and a task-language instruction; they predict 16-step action chunks containing seven arm-joint commands and one gripper-position command. We initialize every policy from $\pi_{0.5}$-base except Place Pen in Cup, which is initialized from $\pi_{0.5}$-DROID. The standard recipe optimizes the flow-matching imitation objective with AdamW for 20,000 updates at batch size 32. Policies use $224\times224$ images. Joint-position policies predict arm targets relative to the current joint configuration; the Place Pen in Cup velocity policy uses $\pi_{0.5}$-DROID. Gripper targets remain absolute. We compare full-data training with subsets selected by \MethodName{}, random sampling, DemInf~\citep{hejna2025robot}, human labels, and, in simulation, QoQ~\citep{lee2026quality}.

\paragraph{Evaluation.}
We assign a label of $1$ to partially observable demonstrations and $2$ to fully observable demonstrations. For each density-model seed, we rank demonstrations by score and compute the mean label of each retained subset. We report rankings over the full evaluation population, including demonstrations used to fit the density models. For the human reference, we rank fully observable demonstrations ahead of partially observable ones. For policy evaluation, we compute the fraction of successful rollouts separately for each task before averaging across the six tasks.

\paragraph{Success criteria.}
In \emph{Thread Needle}, the needle must pass through the target opening. In \emph{Insert Fork}, the robot must insert the fork into the rack. \emph{Place Pen in Cup} requires the pen to be inside the cup at the end of the rollout. \emph{Hang Cup} requires the cup to hang securely on the stand. In \emph{Insert Tool into Holder}, the tool must remain in the holder without falling out. In \emph{Plug in Ethernet Cable}, the robot must insert the connector into the port.

\subsection{Curation Baselines}
\label{app:curation_baselines}
\paragraph{DemInf.}
DemInf~\citep{hejna2025robot} learns low-dimensional representations of state-action chunks and estimates their mutual information nonparametrically. It averages transition-level estimates to obtain a trajectory-level demonstration-quality score for ranking and selection.

\paragraph{QoQ.}
QoQ~\citep{lee2026quality} uses influence functions to estimate each training state-action pair's contribution to reducing validation loss. It aggregates these estimates within trajectories to rank demonstrations for selection. We evaluate QoQ on Thread Needle and Insert Fork.

\subsection{Retention Ratios and Matched Subsets}
\label{app:retention_ratios}
\begin{samepage}
For a dataset containing $N$ demonstrations, a retention ratio $\rho$ specifies a subset of $K_\rho=\operatorname{round}(\rho N)$ trajectories (Eq.~\ref{eq:filter}). We evaluate $\rho\in\{40\%,60\%,80\%\}$, with the full-data condition retaining all demonstrations. At each ratio, all ranking methods retain the same number of top-ranked trajectories for a given task. The random baseline retains the same number of trajectories sampled without using any curation score. Thus, comparisons at a fixed retention ratio control for training-set size and isolate the effect of which demonstrations are retained.\par
\end{samepage}

\begin{figure}[htbp]
    \centering
    \includegraphics[width=\textwidth]{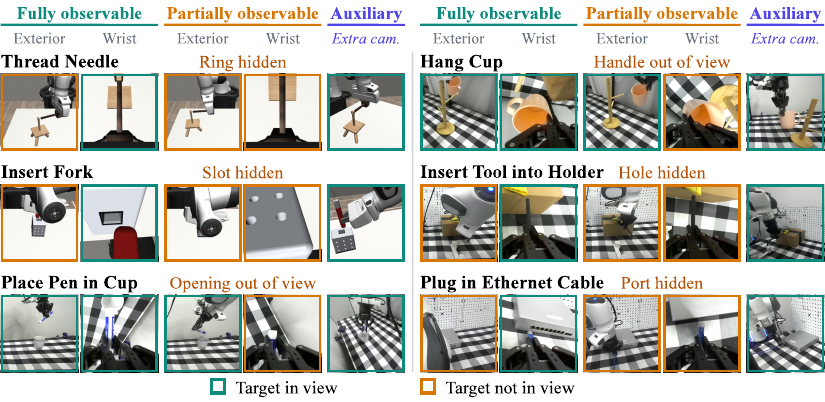}
    \caption{\textbf{Tasks with the auxiliary extra-camera view.} Each row shows a fully and a partially observable demonstration of one task at the same interaction phase in the policy's exterior and wrist views, followed by the auxiliary extra camera for the partially observable demonstration. Outlines mark whether the task-critical target is in each view. The extra camera, used only by \MethodName{}-extra for scoring, still shows the target when the policy views miss it.}
    \label{fig:tasks_aux_views}
\end{figure}

\end{document}